\pdfoutput=1
\documentclass[conference]{IEEEtran}
\IEEEoverridecommandlockouts
\usepackage{cite}
\usepackage{amsmath,amssymb,amsfonts}
\usepackage{graphicx}
\usepackage{textcomp}
\usepackage{xcolor}
\usepackage{subcaption}
\usepackage{booktabs}
\usepackage{makecell}
\usepackage{placeins}
\usepackage{float}
\usepackage{dblfloatfix}  
\usepackage{tikz}
\usepackage{algorithm}
\usepackage{algpseudocode}
\usepackage{enumitem}
\usepackage{comment}
\usetikzlibrary{positioning, arrows.meta, calc}
\def\BibTeX{{\rm B\kern-.05em{\sc i\kern-.025em b}\kern-.08em
    T\kern-.1667em\lower.7ex\hbox{E}\kern-.125emX}}
\makeatletter
\newcommand{\linebreakand}{%
  \end{@IEEEauthorhalign}
  \hfill\mbox{}\par
  \mbox{}\hfill\begin{@IEEEauthorhalign}
}
\makeatother
\begin{document}


\title{From Offline Pretraining to In-Situ Adaptation: Feedback Control Optimizer for Spiking Neural Networks\thanks{This work has been submitted to the IEEE for
possible publication. Copyright may be transferred without notice, after which
this version may no longer be accessible.}\\
}

\author{

\IEEEauthorblockN{1\textsuperscript{st} Xingshuo Wen}
\IEEEauthorblockA{
\textit{Peter-Gruenberg-Institute (PGI-14)}\\
\textit{Forschungszentrum Juelich GmbH}\\
Juelich, Germany\\
x.wen@fz-juelich.de
}
\and

\IEEEauthorblockN{2\textsuperscript{nd} Ming-Jay Yang}
\IEEEauthorblockA{
\textit{Peter-Gruenberg-Institute (PGI-14)}\\
\textit{Forschungszentrum Juelich GmbH}\\
Juelich, Germany\\
m.yang@fz-juelich.de
}

\linebreakand

\IEEEauthorblockN{3\textsuperscript{rd} Michael Schiek}
\IEEEauthorblockA{
\textit{Peter-Gruenberg-Institute (PGI-14)}\\
\textit{Forschungszentrum Juelich GmbH}\\
Juelich, Germany\\
}
\and

\IEEEauthorblockN{4\textsuperscript{th} John-Paul Strachan}
\IEEEauthorblockA{
\textit{Peter-Gruenberg-Institute (PGI-14)}\\
\textit{Forschungszentrum Juelich GmbH}\\
Juelich, Germany\\
j.strachan@fz-juelich.de
}

}

\newif\ifsubmit

\submittrue

\ifsubmit
\newcommand\tab[1][1cm]{\hspace*{#1}}
    \newcommand{\erik}[1]{}
    \newcommand{\michael}[1]{}
    \newcommand{\johnpaul}[1]{}
    \newcommand{\mingjay}[1]{}
    \newcommand{\todo}[1]{}
    \newcommand{\tocite}[1]{}
    \newcommand{\addition}[1]{#1}
    \newcommand{\deletion}[1]{}
    \newcommand{\rev}[1]{{\color{black}#1}}
    \newcommand{\revnew}[1]{{\color{black}#1}}
\else
    \newcommand\tab[1][1cm]{\hspace*{#1}}
    \definecolor{comments}{rgb}{0.3, 0.7, 1.0}
    \newcommand{\erik}[1]{[{\color{comments}Erik: #1}]}
    \newcommand{\michael}[1]{[{\color{comments}Michael: #1}]}
    \newcommand{\johnpaul}[1]{[{\color{comments}John Paul: #1}]}
    \newcommand{\mingjay}[1]{[{\color{comments}Ming-Jay: #1}]}
    \newcommand{\todo}[1]{[{\color{red}TODO: #1}]}
    \newcommand{\tocite}[1]{[{\color{red}CITE: #1}]}
    \newcommand{\addition}[1]{[{\color{green!70!black}Add: #1}]}
    \newcommand{\deletion}[1]{}
    \newcommand{\rev}[1]{{\color{blue}#1}}
\fi

\maketitle
\begin{abstract}
Biologically inspired spiking neural networks (SNNs), combined with neuromorphic hardware, offer a promising route toward low-power, event-based computation. Trained with local learning rules, SNNs are well suited for online and on-chip learning, as they avoid the global error backpropagation and extensive memory access required by conventional artificial neural networks (ANNs) training. A recently proposed feedback-control optimizer (FCO) showed that SNNs trained with local feedback signals can reach competitive performance on classification tasks. However, its demonstrations were restricted to single-layer networks, and extending the local feedback signal to deeper SNNs with complex neuronal dynamics remains an open problem.

In this work, we propose a two-stage pipeline: a recurrent SNN with adaptive neurons is pretrained offline with backpropagation through time (BPTT), and its readout is then adapted on chip with the feedback-control optimizer (FCO). We evaluate the pipeline on event-based temporal benchmarks and assess its compatibility with neuromorphic hardware implementations under low-precision weights and device mismatch. The hybrid pipeline shows strong resilience to both: FCO adaptation recovers most of the accuracy lost to aggressive post-training quantization and keeps accuracy stable across mismatch levels at which the frozen pretrained network degrades strongly, while substantially reducing the variability of accuracy under simulated device mismatch. In a simulated post-deployment scenario, the pipeline further adapts to new data samples absent from training using only a few samples per class. By combining offline-learned temporal representations with local on-chip readout adaptation, the pipeline provides a practical route toward neuromorphic hardware implementation and edge deployment.

\end{abstract}


\section{Introduction}
Deep artificial neural networks (ANNs) trained with error backpropagation (BP) have been the canonical tools for achieving benchmark performance in various machine-learning tasks, ranging from image classification and speech recognition to natural language processing. However, in certain edge-application scenarios where power efficiency, noise tolerance, and continuous online learning are favoured, training such deep ANNs in situ with BP after deployment may be unsuitable for several reasons. First, the training of deep ANNs generally relies on computationally intensive hardware accelerators such as GPUs \cite{shrestha2018slayer}. Second, BP algorithm requires a phase separation of inference from learning \cite{nokland2016direct, ortner2025rapid, bohnstingl2022biologically}. Third, its credit-assignment mechanism is non-local, requiring the storage and retrieval of intermediate network states and therefore substantial memory access \cite{saponati2025feedback, neftci2019surrogate, bellec2020solution}.
On the other hand, biologically inspired spiking neural networks (SNNs) communicate in an event-based manner using sparse spiking rather than dense continuously valued activations, as in ANNs \cite{baronig2025advancing}, which allows energy efficient hardware implementations for portable, low-powered devices \cite{bittar2022surrogate}. Recent studies have shown that SNNs can be trained to perform various tasks using surrogate-gradient backpropagation \cite{neftci2019surrogate}. Furthermore, SNNs can be trained using local learning rules, such as the novel feedback-control optimizer presented by Saponati et al\cite{saponati2025feedback}. When implemented on neuromorphic hardware, SNNs have demonstrated the potential for orders-of-magnitude lower power consumption and reduced dependence on massive data storage and global error propagation \cite{baronig2025advancing, saponati2025feedback}.
Given recent advances in SNN research, adaptive leaky integrate-and-fire (adLIF) neurons have emerged as attractive neuron models for neuromorphic systems. Through their more complex dynamics, including spike-frequency adaptation (SFA) and, in current-based formulations, subthreshold oscillations, adLIF neurons have demonstrated superior performance over networks of conventional LIF neurons on multiple spatio-temporal processing tasks \cite{baronig2025advancing}.


The key contributions of this work are summarized as follows:

\begin{itemize}[leftmargin=1em, itemsep=3pt]
    \item \textbf{Temporal feature extraction with FCO:}
    We evaluate the temporal feature extraction capabilities
    of FCO on two event-based classification tasks.

    \item \textbf{Beyond single-layer FCO with adLIF:}
    We introduce a hybrid learning pipeline that combines
    offline pretraining of an adLIF spiking neural network
    using BPTT with surrogate gradients and subsequent
    online readaptation using FCO. This substantially improves the classification performance of the FCO while retaining its key advantages of local and online
    learning.
    \item \textbf{Evaluation of robustness to hardware non-idealities:} We stress-tested the hybrid pipeline across various weight precisions and device-mismatch levels, with mismatch applied throughout the network, demonstrating its resilience to hardware non-idealities.
    \item \textbf{Post-deployment few-shot learning:}
    We demonstrate the ability of the proposed framework
    to rapidly adapt to unseen data using only a small number of samples. The FCO-based readaptation
    achieves classification performance close
    to a strong theoretical baseline employing a non-spiking
    readout optimized with BPTT and Adam, and exceeds its
    performance in certain cases.
\end{itemize}

\section{Methods and Tools}
\subsection{Feedback-control optimizer}
As described by Saponati et al.~\cite{saponati2025feedback}, the feedback-control optimizer draws on earlier feedback-control approaches to credit assignment, in particular the deep feedback control (DFC) method of Meulemans et al.~\cite{meulemans2021credit}, and adapts it to the spiking regime. The FCO architecture  consists of two basic elements: (1) a single layer comprising $N$ LIF output neurons and (2) a controller comprising N pairs of positive and negative control neurons, with one pair assigned to each output neuron. The controller, which is active only during training, encodes the difference between the output and target activity at each time step in the form of spike trains. These spike trains generate a feedback current that modulates synaptic plasticity and drives the network output toward the target dynamics \cite{haag2026mixed, saponati2025feedback}. 

\begin{algorithm}[!t]
\caption{Feedback-Control Optimizer (FCO)}
\label{alg:fco}
\footnotesize
\begin{algorithmic}
\Require $\mathbf{s}^{\mathrm{in}}_{1:T}$,
         $\mathbf{s}^{\mathrm{trg}}_{1:T}$, $\eta$
\State Initialize neuronal states and $W$
\For{$t=1,\ldots,T$}
    \State $I_t^{\mathrm{ff}}
    \gets \beta I_{t-1}^{\mathrm{ff}}
    + W\mathbf{s}^{\mathrm{in}}_t$
    \State $I_t^{\mathrm{fb}}
    \gets \beta I_{t-1}^{\mathrm{fb}}
    + Q^p\mathbf{s}^p_{t-1}
    + Q^n\mathbf{s}^n_{t-1}$
    \State Update $\mathbf{s}^{\mathrm{out}}_t,
    \mathbf{s}^{p}_t,\mathbf{s}^{n}_t$
    \State $W \gets W +
    \eta I_t^{\mathrm{fb}}
    (\mathbf{s}^{\mathrm{in}}_t)^\top$
\EndFor
\end{algorithmic}
\end{algorithm}
Here shown in Algorithm 1, $W$ denotes the feedforward synaptic weights,
$I_t^{\mathrm{ff}}$ and $I_t^{\mathrm{fb}}$ the feedforward
and feedback currents, respectively, and
$\beta = 1-\Delta t/\tau_c$ the synaptic-current decay factor ($\Delta t$ stands for simulation time step).
The vectors $\mathbf{s}_t^{\mathrm{in}}$,
$\mathbf{s}_t^{\mathrm{out}}$, $\mathbf{s}_t^{p}$, and
$\mathbf{s}_t^{n}$ denote the input, output, positive-controller,
and negative-controller spikes, while $Q^p$ and $Q^n$ are the
corresponding feedback weights and $\eta$ is the learning rate.
\subsection{Adaptive LIF neurons}
\par
The LIF neuron is a commonly used neuron model in SNNs \cite{bittar2022surrogate, baronig2025advancing}. The LIF neuron model has only one state variable. It can reproduce class 1 excitability dynamics of biological neurons, but not the more complex class 2 excitability dynamics, such as subthreshold membrane-potential oscillations and spike-frequency adaptation (SFA). In SFA, the firing frequency is relatively high at the onset of sustained stimulation and then gradually decreases, a spiking behaviour commonly observed in excitatory neurons of the mammalian neocortex\cite{izhikevich2004model, baronig2025advancing}. As shown in Eq.\eqref{eq:adlif_membrane}, by adding a second time-varying state variable, the adaptation current q(t), the resonating and oscillating behaviour of class 2 neurons in response to stimulation can be modelled \cite{baronig2025advancing}. \par
In Eq.\eqref{eq:adlif_q}, the parameter $a$ determines the coupling between the membrane potential u(t) and the adaptation current q(t), whereas $b$ scales the inhibitory feedback from the neuron’s output spikes through q(t), leading to SFA. The time constants \(\tau_m\) and \(\tau_q\), together with $a$, determine the intrinsic resonance frequency and decay dynamics of an adaptive LIF neuron. All four parameters, together with the synaptic weights, can be learned using surrogate-gradient BPTT. With this small extension to the neuron model, significant performance improvements over the vanilla LIF neuron model have been observed on several benchmarks \cite{baronig2025advancing, bittar2022surrogate}. 
Following Baronig \textit{et al}., we adopted the Symplectic Euler (SE) discretization of the adaptive leaky integrate-and-fire (adLIF) neuron model, which offers improved stability, expressivity, and trainability \cite{baronig2025advancing}; notation is adapted here for consistency. Its dynamics are given by
\begin{equation}
    \tau_m \dot{v}(t)
    = -v(t) + I(t) - q(t),
\label{eq:adlif_membrane}
\end{equation}
\begin{equation}
    \tau_q \dot{q}(t)
    = -q(t) + a\,v(t) + b\,z(t),
\label{eq:adlif_q}
\end{equation}
where $v(t)$ denotes the membrane potential, $q(t)$ the
adaptation variable, $I(t)$ the input current, and $z(t)$ the
output spike train. The constants $a$ and $b$ determine the
coupling of the membrane potential and spiking activity to the
adaptation dynamics, respectively, while $\tau_m$ and $\tau_q$
denote the corresponding time constants.

\section{Dataset}
\subsection{The N-MNIST Dataset}
To evaluate the event-based classification capability of the networks, this work employs the N-MNIST spiking neuromorphic dataset created by Orchard et al., where the classic MNIST dataset is converted into a neuromorphic dataset using an ATIS event camera mounted on a pan/tilt platform~\cite{orchard2015converting}. The N-MNIST dataset contains 60,000 training digits (here we split 10\% for the validation set) and 10,000 testing digits in the range 0--9, each represented over a spatial resolution of $34 \times 34$ pixels~\cite{orchard2015converting,cohen2016skimming}.
\subsection{The Spiking Heidelberg Digits Dataset}
The Spiking Heidelberg Digits dataset (SHD) is employed to further evaluate the temporal event-based classification capability of the proposed approach, where audio recordings of spoken digits in both German and English, ranging from 0 to 9 and recorded from 12 different speakers, are converted into spiking data through a biologically inspired inner-ear model\cite{cramer2020heidelberg}. The training set contains 8,156 samples, and the test set consists of 2,264 samples; we split 20\% of the training samples as the validation set.
\section{Task description}
\subsection{Event-based temporal classification task with the feedback control optimizer}

First, to test the classification ability of a single-layer FCO network on event-based data, we applied it directly to N-MNIST, with target firing rates of 150Hz for the output neuron of the correct class and 1Hz for the other classes. 
\begin{figure}[!t]
    \centering
    \includegraphics[width=\linewidth]{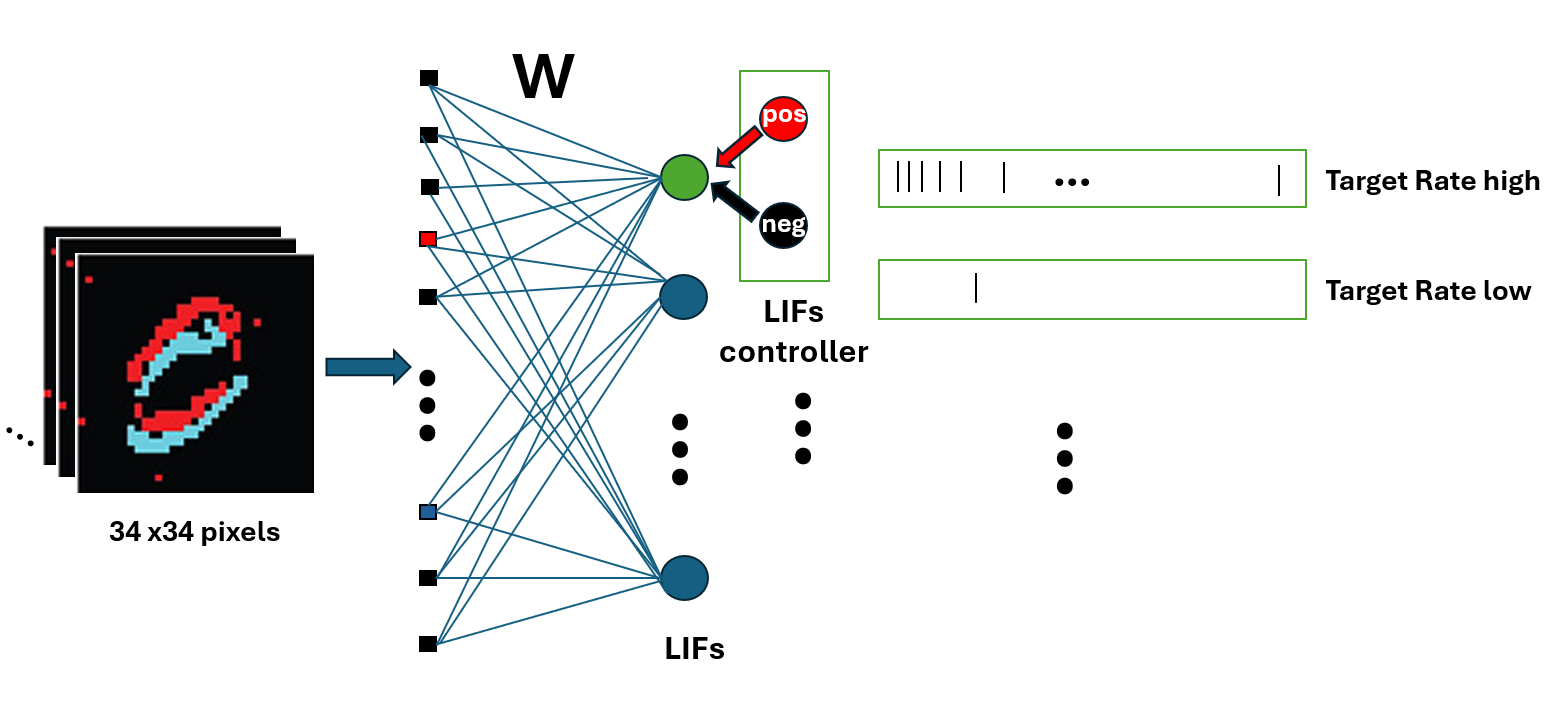}
    \caption{Architecture of a single layer of feedback control optimizer network consisting of 10 output LIF neurons and 20 controller LIF neurons}
    \label{fig: single layer FCO}
\end{figure}

\par As shown in Fig.\ref{fig: single layer FCO}, each event frame is reshaped into a single column of 2312 pixel values and directly fed into the single-layer feedback control optimizer network. For each output neuron, there are two dedicated controller neurons that, through the feedforward weight matrix $W$, either push the firing rate of the output neuron up or pull it down by modifying the matrix weights using the error to match the target firing rate. The output neuron representing the correct class is trained to reach a higher target firing rate, while all other neurons fire at a lower rate.
As shown in Fig.\ref{fig: FCO LIF on NM}, with 30 neurons in total (10 output and 20 controller neurons), a single FCO layer reaches 80.4\% on N-MNIST, in the range of SKIM networks with 500–1,000 hidden neurons (76.4–81.5\%)~\cite{cohen2016skimming} and STDP-based networks with several hundred neurons (77.4–83.9\%)~\cite{iyer2021neuromorphic}. A single layer of FCO network has demonstrated the level of classification accuracy that is highly comparable to several network architectures trained by non-gradient based methods that possess a substantially larger number of neurons. 

\subsection{Tasks with the pretrained feedback control optimizer (FCO)}
\begin{figure*}[!t]
    \captionsetup[subfigure]{skip=0pt}
    \centering
    \begin{subfigure}{\textwidth}
        \centering
        \includegraphics[width=0.6\textwidth]{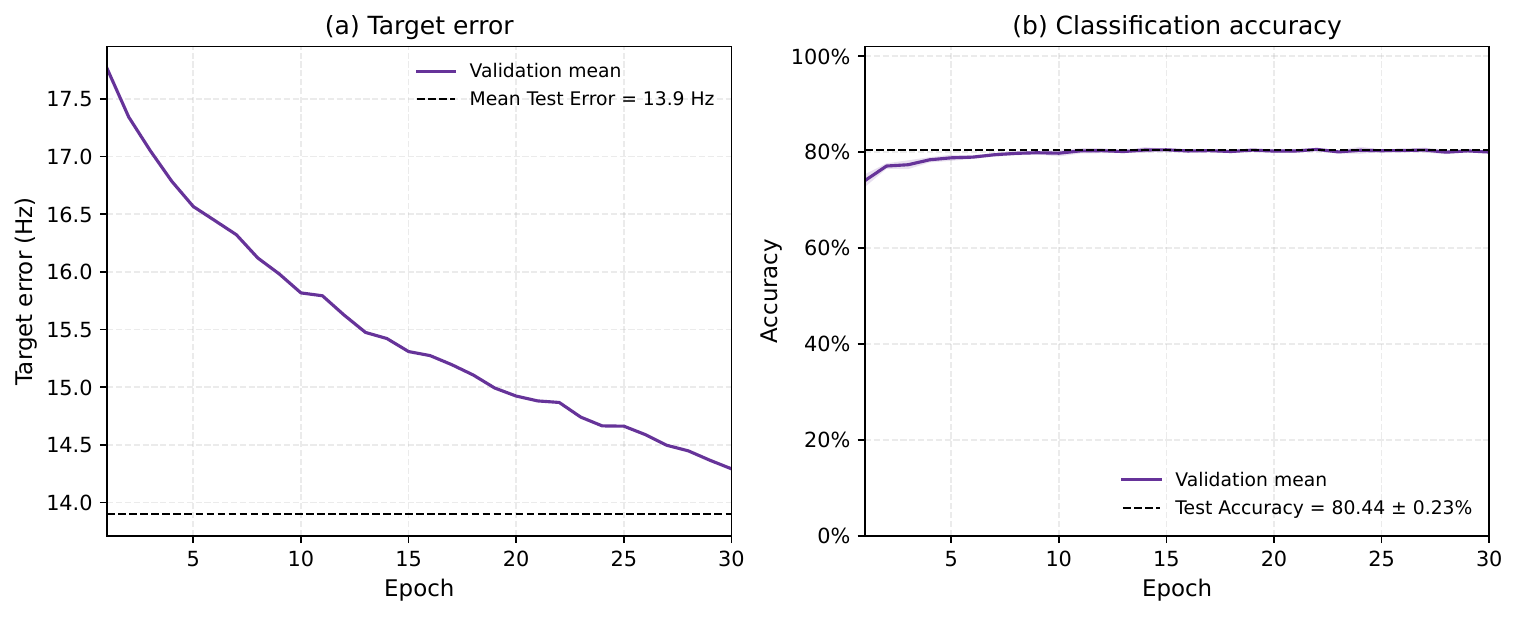}
        \caption{}
        \label{fig: FCO LIF on NM}
    \end{subfigure}

    \begin{subfigure}{\textwidth}
        \centering
        \includegraphics[width=0.6\textwidth]{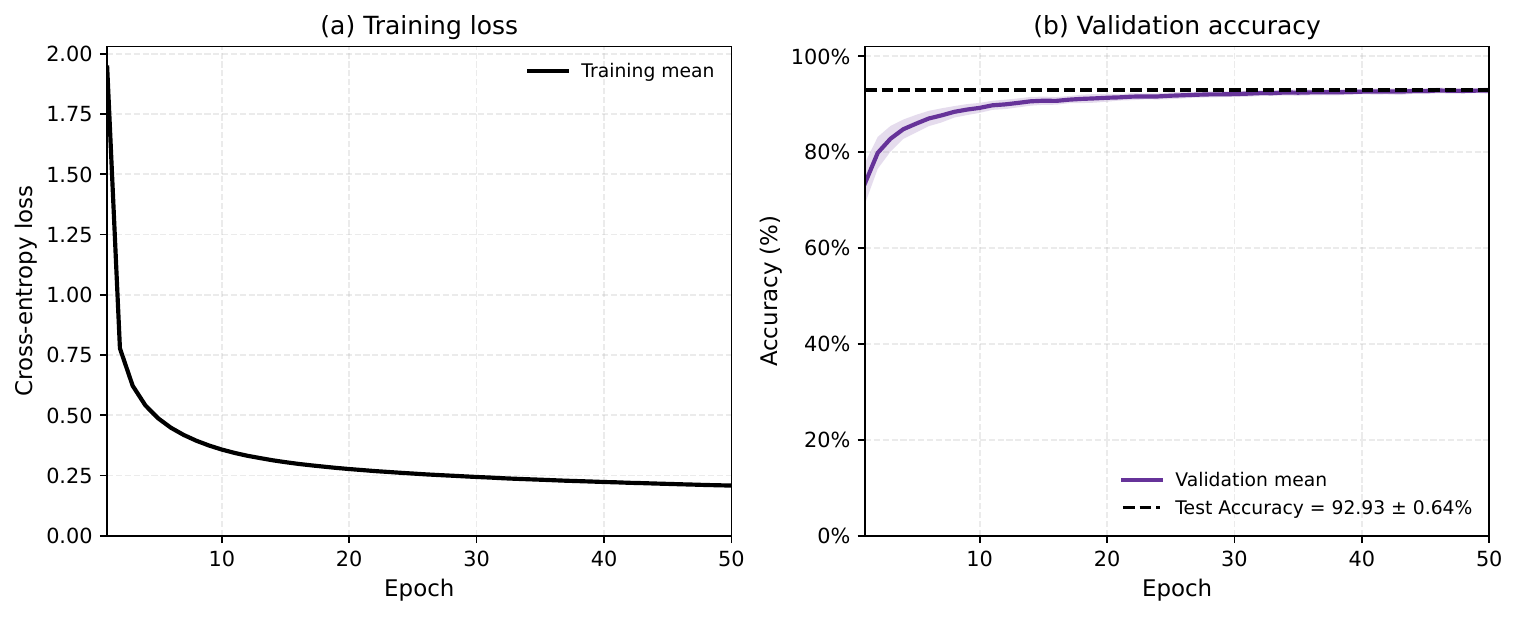}
        \caption{}
        \label{fig: LI on NM}
    \end{subfigure}

    \begin{subfigure}{\textwidth}
        \centering
        \includegraphics[width=0.6\textwidth]{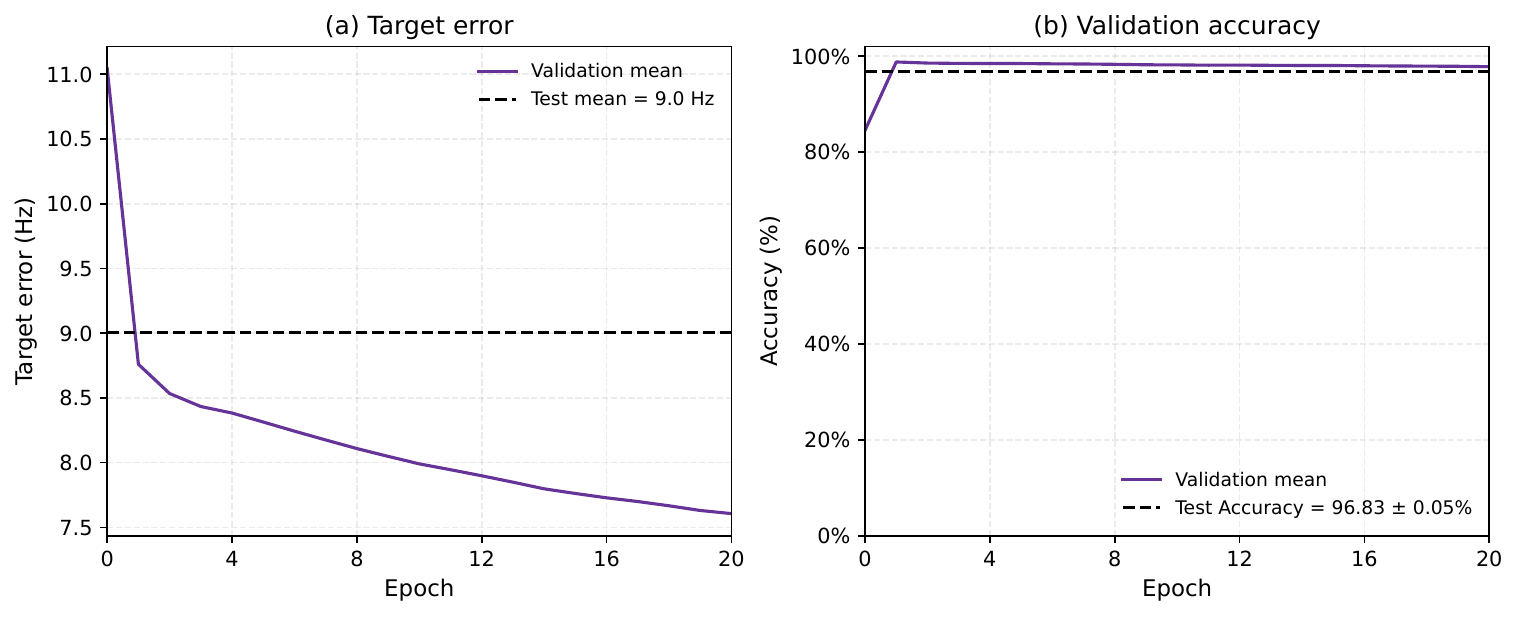}
        \caption{}
        \label{fig: FCO_NM}
    \end{subfigure}
    \caption{(a) Performance of a single layer of LIF neurons on N-MNIST trained by FCO, reaching a test accuracy of 80.44 $\pm$ 0.23\%. (b) Performance of a single layer of ten LI neurons on N-MNIST trained by BPTT with Adam optimizer, reaching a test accuracy of 92.93$\pm$ 0.64\%. (c) Performance of the pretrained hybrid network on N-MNIST, the pretraining network consists of single hidden layer of 200 adLIF neurons (128 for SHD in later tasks) and readout layer of 10 LIs, while the posttraining network possesses readout neurons of 10 LIF neurons (Mean $\pm$ SD over ten random seeds).}
    \label{fig:nm_curves}
\end{figure*}

Despite the performance of the FCO on N-MNIST, there are many high-performing SNNs that outperform the single layer FCO in terms of accuracy \cite{iyer2021neuromorphic, zhu2023exploring}. In fact, when trained offline by BPTT with Adam optimizer a single layer of non-spiking Leaky Integrators (LI) could reach higher classification accuracy shown in Fig.\ref{fig: LI on NM} . 
To further improve the classification performance, we turn to the more complex, higher performing adLIF neuron model and employ the aforementioned SE-adLIF network~\cite{baronig2025advancing}, pretrained offline to provide a more suitable initial condition, before replacing its last layer with a single FCO layer as the readout.

\begin{figure}[!t]
    \centering

    \begin{subfigure}{\linewidth}
        \centering
        \includegraphics[width=\linewidth]{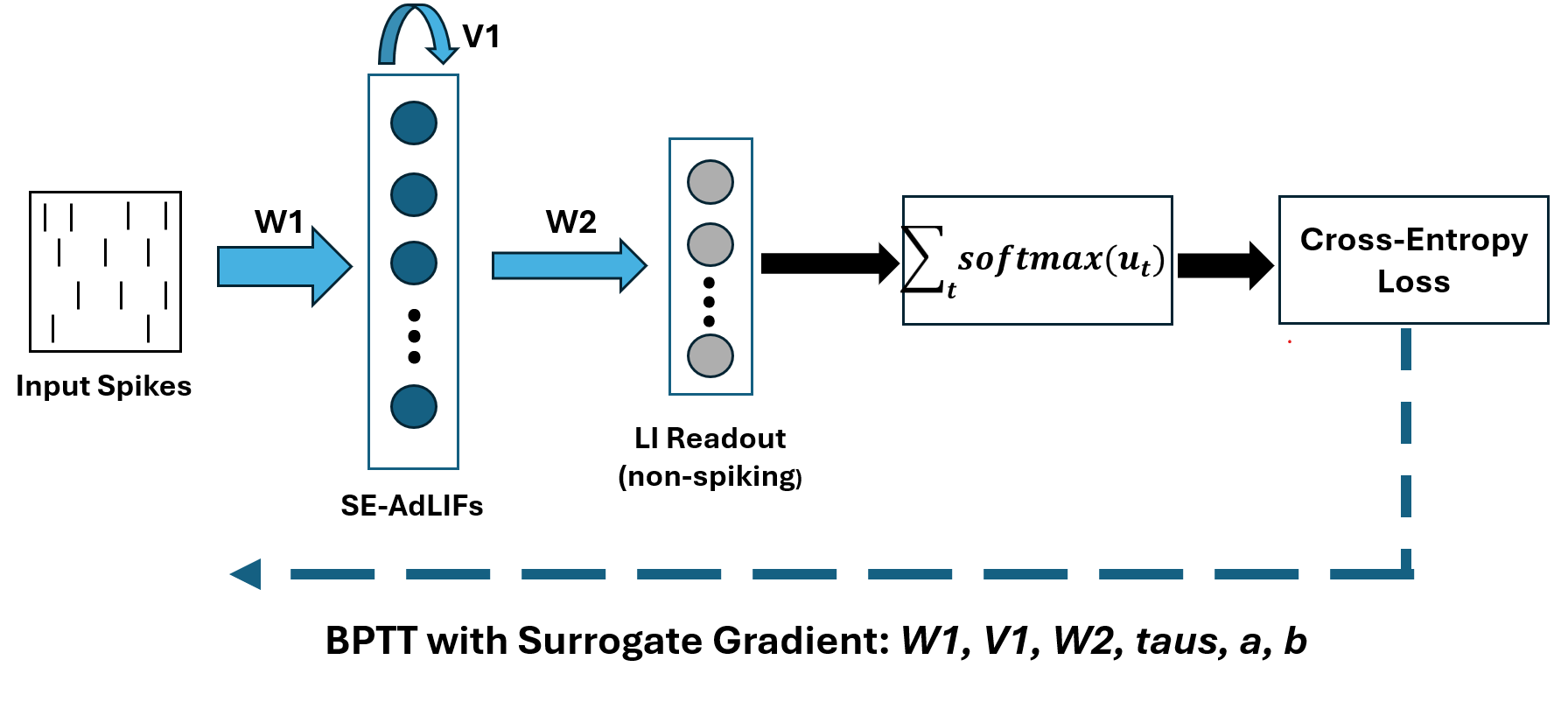}
        \caption{Pretraining Phase}
        \label{fig:pipeline_pre}
    \end{subfigure}
    \hfill
    \begin{subfigure}{1\linewidth}
        \centering
        \includegraphics[width=\linewidth]{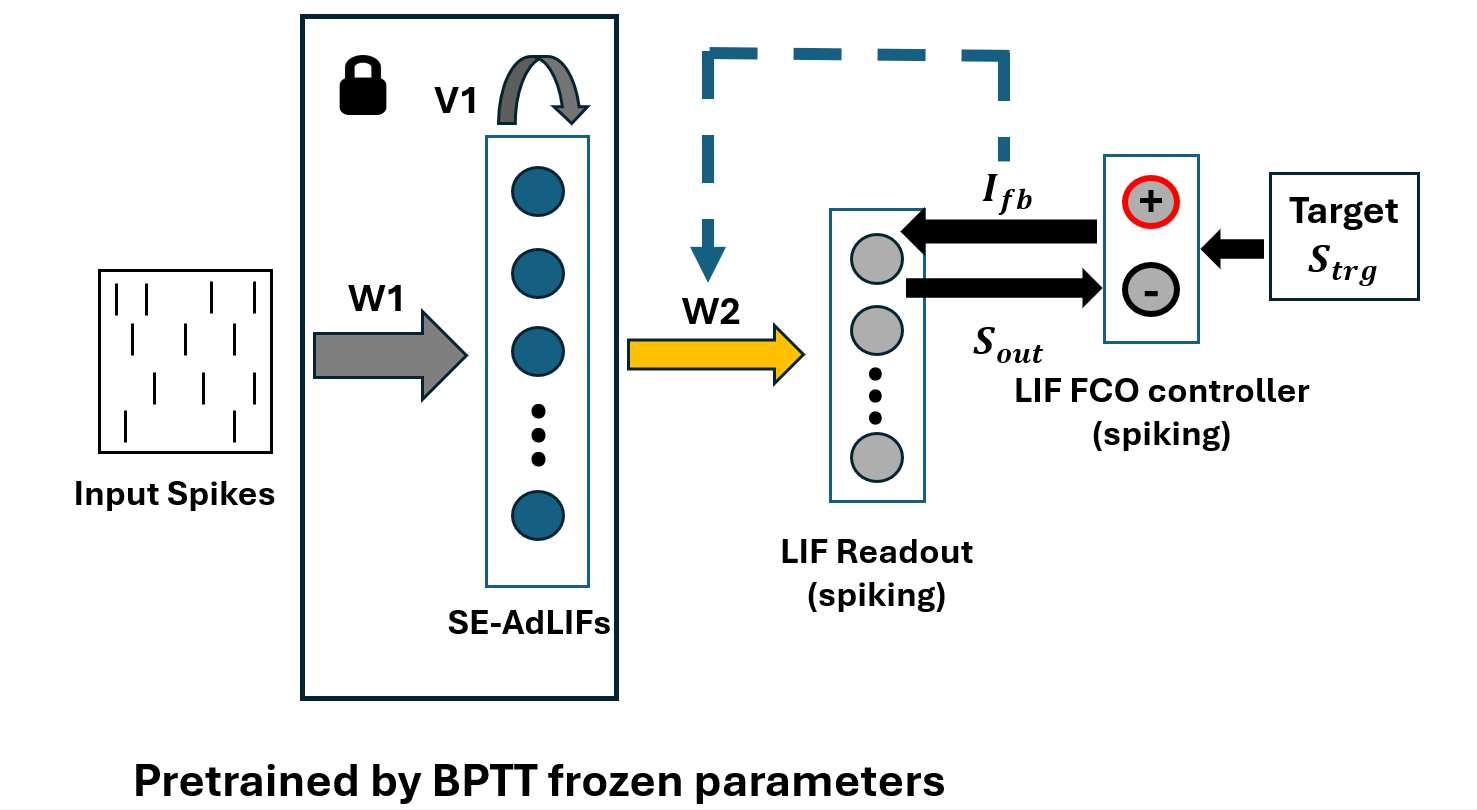}
        \caption{Post-training FCO Calibration Phase}
        \label{fig:pipeline_post}
    \end{subfigure}

    \caption{The hybrid BPTT-FCO training pipeline. In the pretraining phase, a SE-adLIF network of a single hidden layer of adLIF neurons and with a readout layer of non-spiking LIs is trained by BPTT with surrogate gradient. In the post-training phase the LI readout neurons were replaced by LIF spiking neurons paired with FCO controller LIF neurons.}
    \label{fig: pretrain network}
\end{figure}

\par As shown in Fig.\ref{fig: pretrain network} the feedforward input weights W1 and recurrent weights V1 of the adLIF hidden layer, the feed-forward synaptic weight matrix W2 of the LI output layer, together with \(\tau_m\)  and \(\tau_q\)  time constants of the AdLIF neurons and their adaptation parameters $a$ and $b$ are pretrained by BPTT with surrogate gradients using a cross-entropy loss on the softmax of the readout membrane potentials summed over time. 
Then, preserving all the pretrained parameters, the last layer of the network is replaced by the single-layer SNN of the FCO as the readout layer, where each output neuron has a dedicated pair of controller neurons.

The pretrained hybrid adLIF+FCO network has shown significant improvement on N-MNIST, as shown in Fig.\ref{fig: FCO_NM}. To further explore the performance of the hybrid network, we tested it on the SHD dataset, with target firing rates of 180Hz for the correct class and 1Hz otherwise. Although the classification performance of the FCO improved on both benchmarks, the hybrid pipeline after calibration did not outperform network with LI readout trained using BPTT with surrogate gradients. Replacing the non-spiking LI readout by the spiking LIF readout of the FCO reduces classification accuracy, since the pretrained weights were optimized for a graded decision rule — a cumulative sum over time of the softmax of the readout potentials \cite{baronig2025advancing, bittar2022surrogate} — whereas the LIF readout decides by output spike counts. FCO is then activated to recalibrate W2 on the training set, which recovers most of the lost accuracy within the first few epochs. The remaining gap reflects the change from a graded to a spike-count decision, consistent with the lower accuracy of spike-count readouts reported\cite{bittar2022surrogate}.

\begin{table}[!b]
\centering
\caption{Classification test accuracy (\%) on N-MNIST and SHD.
Values are mean $\pm$ standard deviation across ten random seeds.}
\label{tab:accuracy_comparison}
\begin{tabular}{lcc}
\toprule
\textbf{Network} & \textbf{N-MNIST} & \textbf{SHD} \\
\midrule
\makecell[l]{FCO alone\\(single layer, no pretraining)}
  & $80.44 \pm 0.20$ & $17.18\pm 0.74$ \\
\addlinespace
\makecell[l]{SE-adLIF + LI readout\\(BPTT, surrogate gradients)}
  & $97.96 \pm 0.12$ & $93.18 \pm 0.74$ \\
\addlinespace
\addlinespace
\makecell[l]{\textbf{Hybrid: after FCO}\\\textbf{recalibration}}
  & $\mathbf{96.83 \pm 0.05}$ & $\mathbf{90.72 \pm 0.20}$ \\
\bottomrule
\end{tabular}

\vspace{2pt}
{\raggedright\footnotesize (With fixed pretrained weights and evaluation, the test
accuracy after the decoder replacement from non-spiking LI readout to the spiking
readout has dropped to $82.30$\,\% on N-MNIST and $87.99$\,\% on SHD without FCO
calibration.)\par}
\end{table}
\subsection{Online property of the pretrained hybrid network}
\begin{figure*}[!t]
    \centering
    \includegraphics[width=0.65\textwidth]{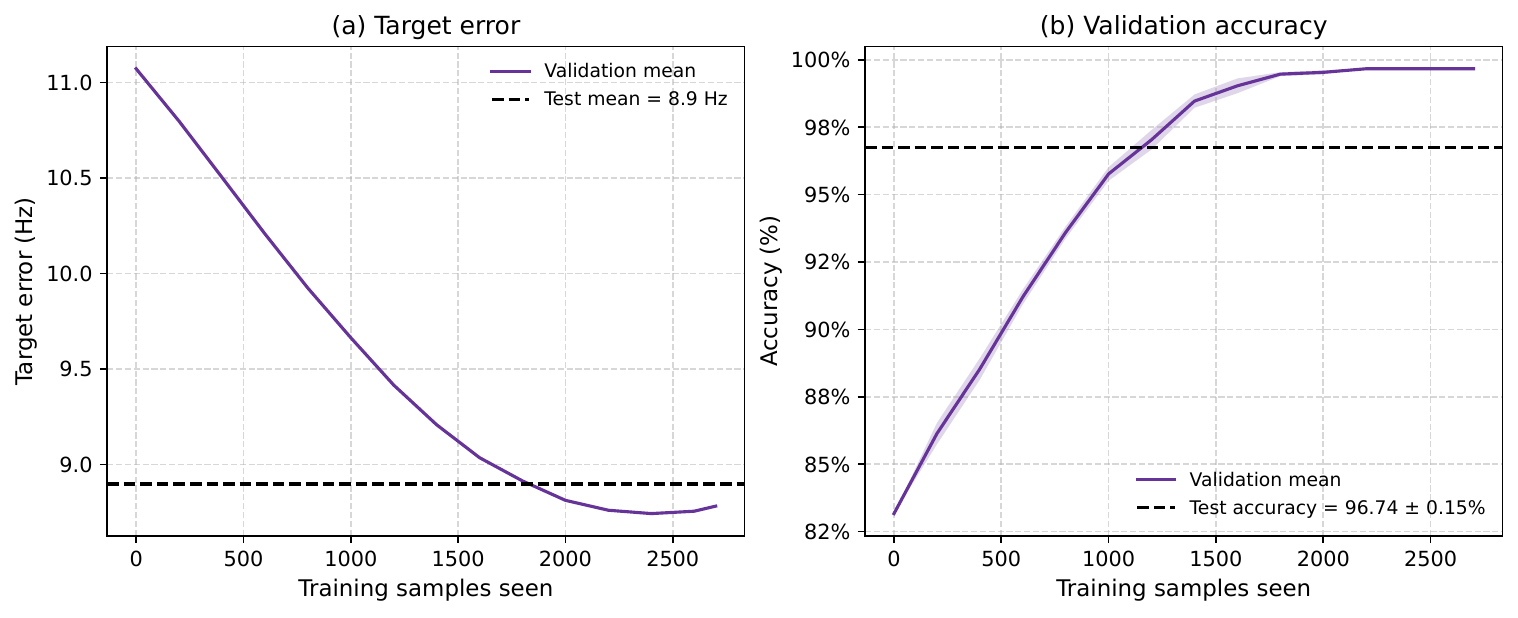}
    \caption{Performance of the same pretrained hybrid network on N-MNIST in online setting where the network receives input samples sequentially without resetting of neural dynamics (Weight is updated continuously, with the readout and controller dynamics carried over within sequences of 25 samples.), the final classification accuracy achieved: 96.74$\pm$ 0.15\% across ten random seeds.}  
    \label{fig: FCO_NM_online}
\end{figure*}

Although the hybrid network remains slightly below the BPTT-trained adLIF network in terms of classification accuracy, the properties of FCO with respect to online learning are retained, as shown in Fig.~\ref{fig: FCO_NM_online}. The network reached classification performance similar to that of offline training after the first 2,000 input samples had streamed through sequentially, without resetting the dynamics of the controller.\cite{saponati2025feedback}. 

\subsection{Write-noise resilience through quantization}
\par
\begin{figure}[!t]
    \centering

    \begin{subfigure}{0.8\linewidth}
        \centering
        \includegraphics[width=\linewidth]{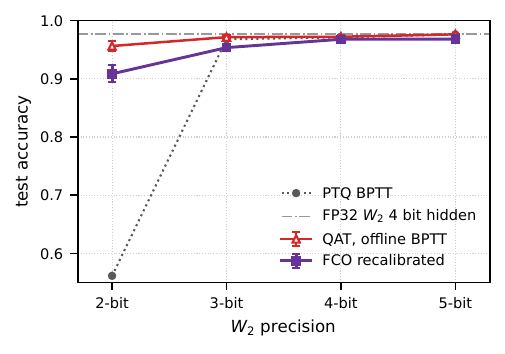}
        \caption{N-MNIST}
        \label{fig:qat_nmnist}
    \end{subfigure}
    \hfill
    \begin{subfigure}{0.8\linewidth}
        \centering
        \includegraphics[width=\linewidth]{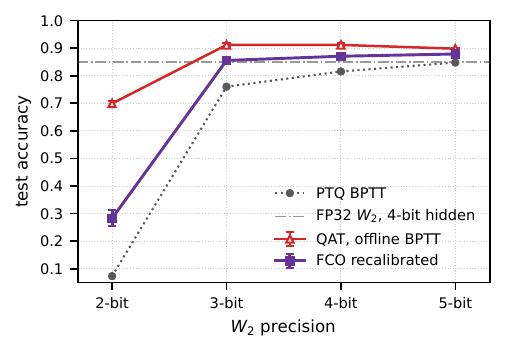}
        \caption{SHD}
        \label{fig:qat_shd}
    \end{subfigure}

    \caption{Classification accuracy on N-MNIST and SHD under different levels of quantization applied to the synaptic weight matrix $W_2$. All networks share the same pretrained hidden layer, with $W_1$ and $V_1$ quantized to 4 bits; only the bit precision of the readout weights $W_2$ varies. The red trace shows the pretrained network with its LI readout, whose $W_2$ is fine-tuned with quantization-aware training (BPTT with the Adam optimizer) at each readout precision. The purple trace shows the same pretrained network with LIF readout, whose $W_2$ is recalibrated by FCO at the same precision. The PTQ trace shows the pretrained network with its LI readout, with $W_2$ post-training quantized and not retrained.The FP32 trace represents the full-precision (32-bit floating-point) test accuracy baseline.}
    \label{fig:qat}
\end{figure}

 Analog devices and emerging memory technology commonly impose limited synaptic-weight precision \cite{buchel2021supervised}. To evaluate the robustness of the pipeline under this constraint, we applied post-training quantization (PTQ) using a symmetric uniform quantizer with a fixed global scale for each weight matrix. The frozen input and recurrent weights, $W_1$ and $V_1$, were quantized to 4 bits, reflecting the limited number of conductance levels that can be reliably programmed into memristive devices \cite{Yang2025_MemristorControl, Yu2024_OuroborosMemristors}, while the readout weights, $W_2$, were quantized to 2, 3, 4 or 5 bits. As shown in Fig.~\ref{fig:qat}, PTQ increasingly degrades the classification accuracy of the pretrained SE-adLIF network as the precision of $W_2$ decreases.

The FCO is then applied for quantization-aware adaptation to recover the lost performance by retraining the $W_2$ synaptic weights. When PTQ causes a substantial performance degradation, the lost performance can be largely recovered within a few epochs of adaptation. When the effect of PTQ is negligible, the FCO provides little additional gain, and the performance gap between the two networks correspondingly decreases.

As a reference, we trained $W_2$ offline using quantization-aware training (QAT) using BPTT with Adam optimizer, using the same initialization, quantization grid, training data, epoch budget, and validation-based model selection. QAT with BPTT and the Adam optimizer was evaluated using the pretrained leaky-integrator (LI) readout, which provides a stronger decoder for the frozen features, whereas the FCO feedback controller requires a spiking readout to compute the rate error. The comparison is therefore conservative with respect to FCO. As a result, QAT with BPTT and the Adam optimizer achieved the highest accuracy across the evaluated bit precisions. Its advantage over FCO-based adaptation was largest at 2 bits and narrowed substantially at 3–5 bits, where the quantization-induced performance loss was relatively small and FCO approached its performance.

Unlike BPTT with the Adam optimizer, FCO achieves on-chip adaptation no longer requiring backpropagation through time or the associated storage of the network's activation history for gradient computation. Furthermore, FCO does not require a strict separation between learning and inference, making it suitable for adaptation directly on-chip \cite{saponati2025feedback}.

\subsection{Impact of device mismatch on classification performances}
\par Analog silicon circuits are subject to process-induced variations, commonly referred to as device mismatch, which introduce fixed parameter variations across fabricated devices \cite{buchel2021supervised}. Device mismatch is regarded as a major challenge in analog circuit design and variability-robust computation \cite{kumar2022hybrid,zendrikov2023brain}. Motivated by studies reporting device-to-device variability in mixed-signal neuromorphic hardware \cite{saponati2025feedback,buchel2021supervised,zendrikov2023brain}, we evaluated the mismatch robustness of the networks on simulated chips, each characterized by an independently sampled mismatch realization that was drawn once and kept fixed throughout all evaluations on that chip.

Different levels of mismatch were introduced into the synaptic and neuronal parameters. For each nominal parameter \(\theta\), its perturbed value on simulated chip \(k\) was defined as
\[
\widetilde{\theta}^{(k)}=\theta M_{\theta}^{(k)},
\]
where the multiplicative mismatch factor was sampled according to
\[
M_{\theta}^{(k)}\sim
\begin{cases}
\operatorname{LogNormal}(-s^2/2,s^2),
& \theta\text{ neural parameters},\\
\mathcal N(1,c_v^2),
& \text{synaptic weights},
\end{cases}
\]
with \(s^2=\ln(1+c_v^2)\). Here, the two arguments of \(\operatorname{LogNormal}\) denote the mean and variance of the underlying Gaussian distribution. Both multiplier distributions have unit mean and coefficient of variation \(c_v\), which controls the mismatch level. The lognormal distribution preserves and ensures the positivity of time constants and firing thresholds. Mismatch factors were sampled independently for each parameter and held fixed throughout evaluation on each simulated chip. In summary, perturbations were applied to the time constants of all neurons, the neuronal parameters \((a,b)\), all synaptic weight matrices subjected to 4-bit PTQ \((W_1,V_1,W_2)\), the neuronal biases, and the firing thresholds. The mismatch level \(c_v\) was varied from \(0\%\) to \(40\%\).

\begin{figure}[t]
    \centering

    \begin{subfigure}{0.75\linewidth}
        \centering
        \includegraphics[width=\linewidth]{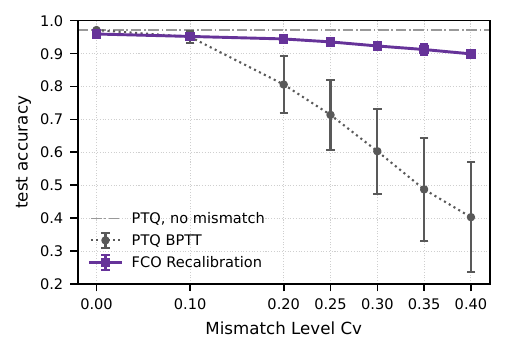}
        \caption{N-MNIST}
        \label{fig:cv_nmnist}
    \end{subfigure}
    \hfill
    \begin{subfigure}{0.75\linewidth}
        \centering
        \includegraphics[width=\linewidth]{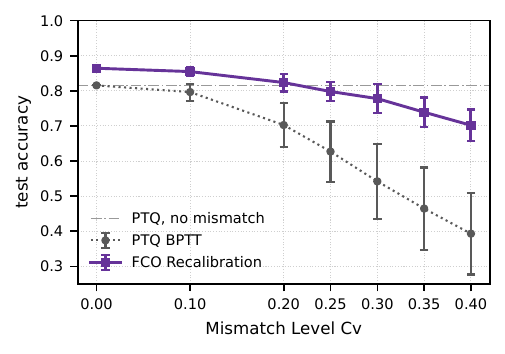}
        \caption{SHD}
        \label{fig:cv_shd}
    \end{subfigure}

    \caption{Classification results of the 4-bit quantized networks on N-MNIST and SHD across different levels of device mismatch.The purple trace represents the classification performance of the pretrained network with a spiking readout recalibrated by FCO. The grey trace represents the pretrained network with its non-spiking LI readout, without recalibration, and the “PTQ, no mismatch” trace is its PTQ baseline performance without mismatch.}
    \label{fig:cv}
\end{figure}

As shown in Fig.~\ref{fig:cv}, after only five epochs of adaptation using the FCO, the network performance remains highly resilient across different levels of device mismatch while maintaining a small chip-to-chip spread. In contrast, the performance of the pretrained network without adaptation decreases monotonically as the mismatch level increases. Moreover, its chip-to-chip variability remains substantially larger and increases markedly at higher mismatch levels.

\begin{figure*}[!t]
    \centering

    \begin{subfigure}{\linewidth}
        \centering
        \includegraphics[width=0.8\linewidth]{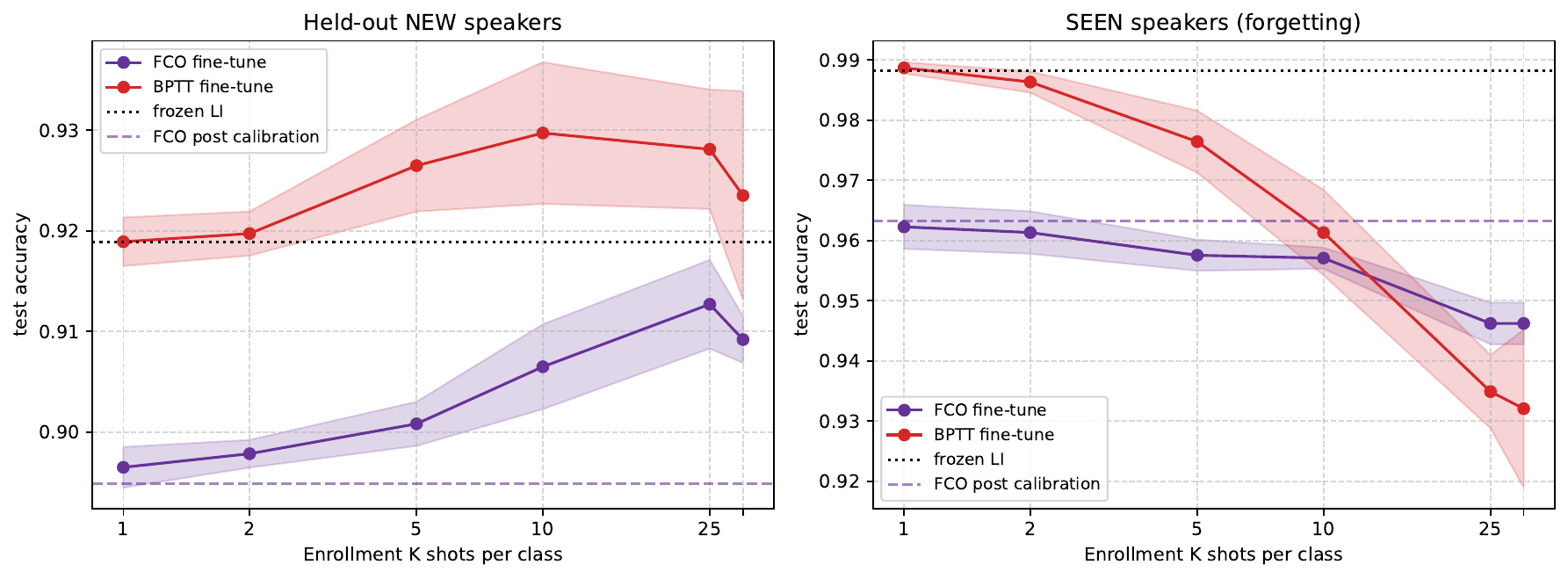}
        \caption{No replays}
        \label{fig:en1}
    \end{subfigure}
    \hfill
    \begin{subfigure}{\linewidth}
        \centering
        \includegraphics[width=0.8\linewidth]{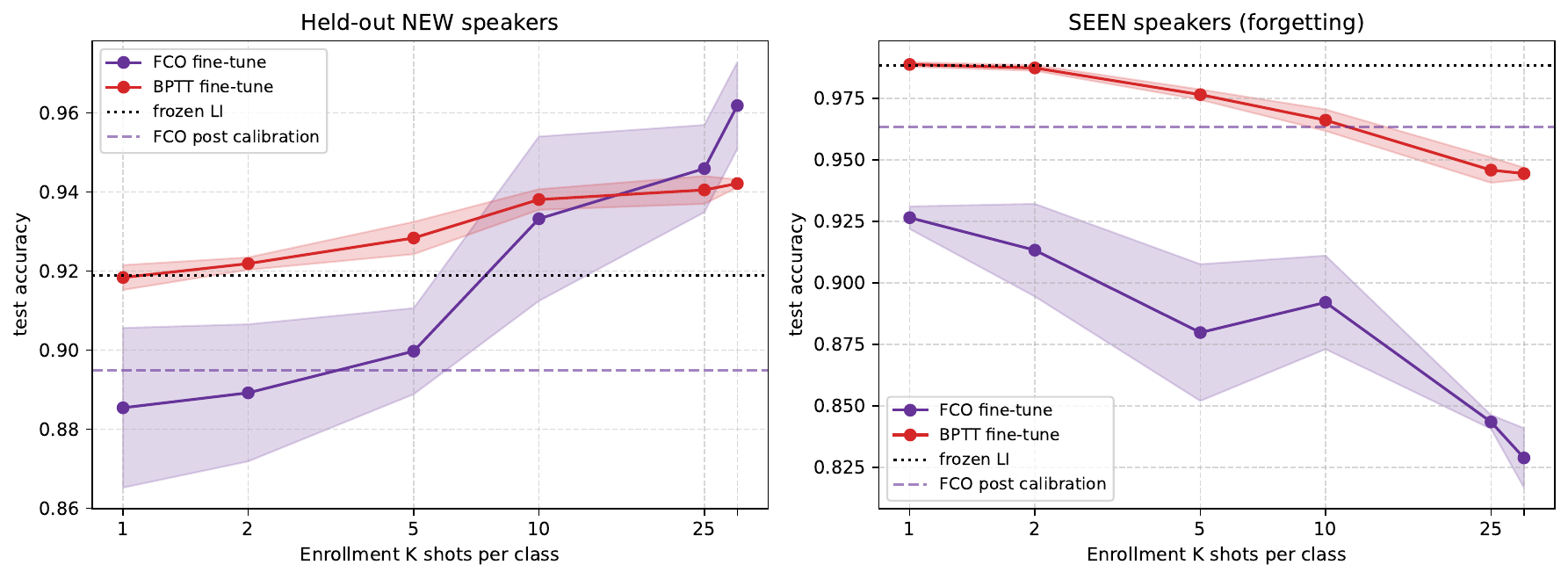}
        \caption{Ten replays}
        \label{fig:en5}
    \end{subfigure}

    \caption{Classification results on unseen (left) and seen data (right) from SHD across different shots of samples K used from each classes.Purple: FCO; red:
BPTT fine-tuning of the LI readout. Dotted and dashed lines: LI and FCO (after calibration) readouts
before enrolment ($K=0$). Results are averaged over five simulated random chips.}
    \label{fig:ens}
\end{figure*}

\begin{figure*}[!t]
    \centering
    \begin{subfigure}{\textwidth}
        \centering
        \includegraphics[width=0.8\textwidth]{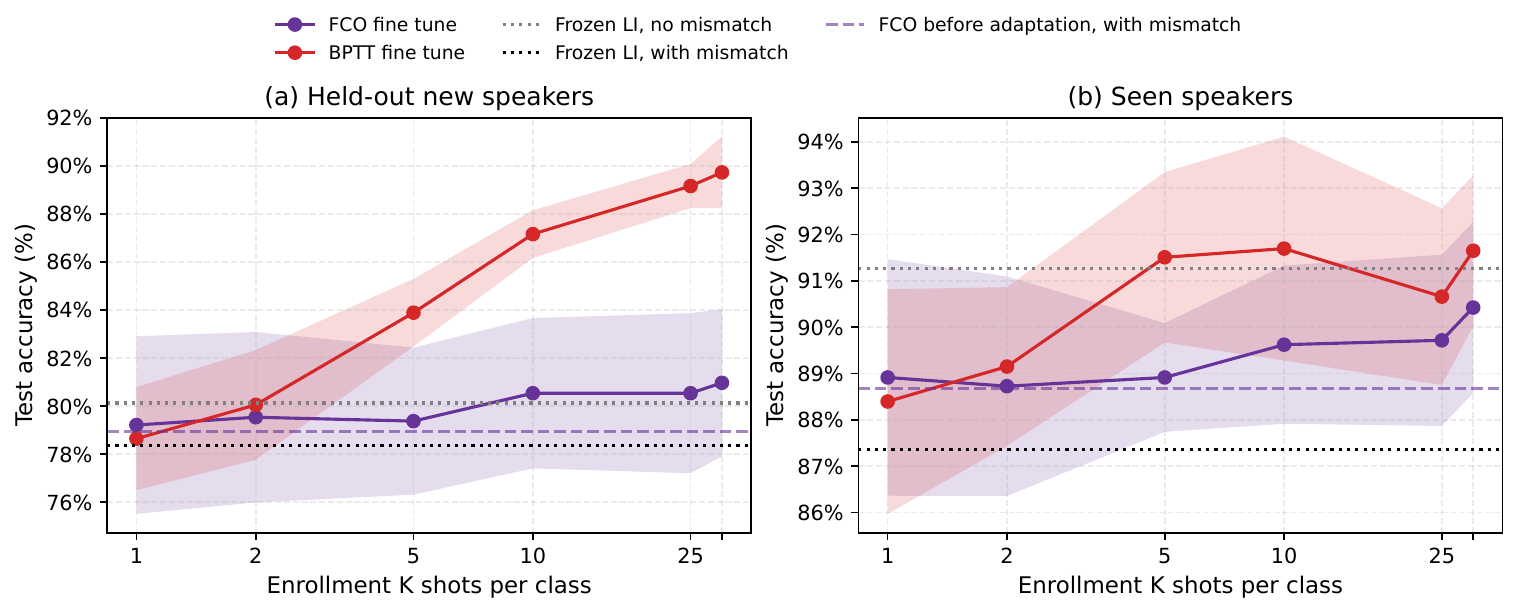}
        \caption{No replays}
        \label{fig:enp1}
    \end{subfigure}

    \vspace{4pt}
    \begin{subfigure}{\textwidth}
        \centering
        \includegraphics[width=0.8\textwidth]{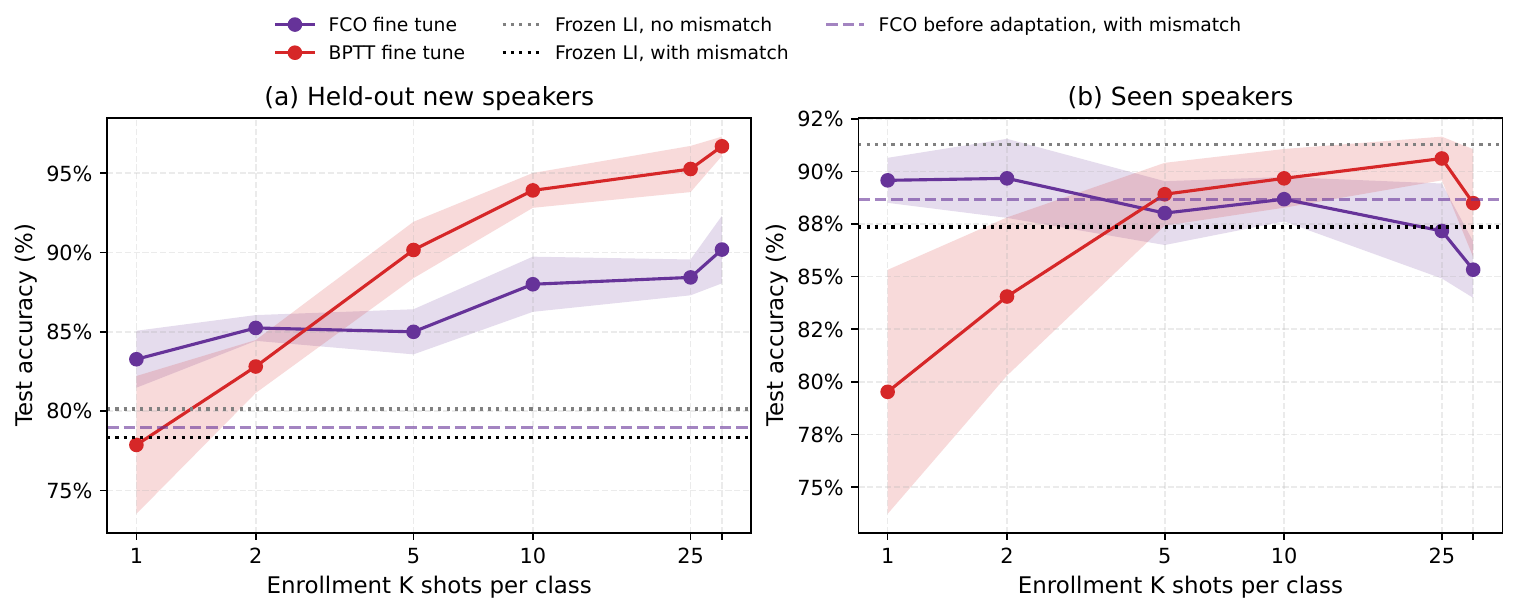}
        \caption{Ten replays}
        \label{fig:enp5}
    \end{subfigure}

    \caption{Classification results on unseen (left) and seen (right) data from SHD across different shots of samples K used from each classes. Each simulated chip uses 4-bit weights and 10 percent of a simulated device mismatch. Results are averaged over five simulated random chips.}
    \label{fig:enps}
\end{figure*}

\subsection{Few-Shot Learning}
To further investigate the ability of the pretrained FCO network to adapt to new data arriving after deployment and unseen during pretraining, we simulated an in-situ learning scenario using an N-way K-shot learning experiment. Here, N = 20 corresponds to the number of classes in the SHD dataset, and K denotes the number of utterance samples (shots) enrolled from each class for learning. In addition to speakers present in the training set, the SHD test set contains two exclusive speakers (speakers 4 and 5) that were not encountered by the network during pretraining. We partitioned the samples from these unseen speakers into three subsets: 48\% for training-set pooling, 12\% for learning-rate fine tuning, and the remaining 40\% for testing.
The pretrained network first underwent 20 epochs of FCO recalibration on the original training set used during pretraining, until its performance converged to the previously reported accuracy in Table 1. Subsequently, the network was retrained using N × K samples from the unseen speakers by the FCO. To investigate the effect of the number of enrolled samples on performance, we gradually increased K. As a baseline, we compared the hybrid network with the adLIF network employing the non-spiking LI readout used during pretraining. For this baseline, the feedforward weight matrix W2 and bias of the readout layer were retrained on the unseen data using BPTT with the Adam optimizer.
Depending on the available buffering capacity, an edge device may store enrolled utterances and replay them during learning. We therefore considered two scenarios: a strict no-replay setting, in which the data stream through the network in a single pass, and a setting with ten replays. The results are shown in Fig.\ref{fig:ens}.
In the no-replay setting, both networks showed improved performance as K increased. Although the adLIF network optimized using BPTT with Adam achieved slightly higher performance across trials, the performance gap narrowed with increasing K. The hybrid network also exhibited in general less forgetting on the previously seen speakers. In the ten-replay setting, the hybrid network showed increasing performance with K, gradually approaching and eventually surpassed that of the adLIF network optimized using Adam with a larger spread. Both networks exhibited forgetting on the previously seen speakers, with the FCO-optimized hybrid network showing greater forgetting. 

To further evaluate the networks under hardware-relevant conditions, we subjected both networks to quantization and hardware mismatch. Previous studies on device variability report mismatch of 5--30\% on
mixed-signal neuromorphic processors~\cite{buchel2021supervised, zendrikov2023brain,saponati2025feedback}.
Here we simulate a mismatch level of $c_v = 10\%$, applied to the synaptic weights
($W_1$, $V_1$, $W_2$), firing thresholds, biases, the time constants of all neurons
including the controller neurons, and the neural adaptation hyperparameters $a$ and $b$.
The mismatch on $W_2$ persists through every weight update, for FCO and
BPTT with Adam Optimizer both. Unlike the spiking readout neurons used by FCO,
the non-spiking LI readout neurons have no firing threshold and are therefore not
subject to threshold mismatch, so the performance of the FCO-adapted network is
evaluated conservatively.
The corresponding results are presented in Fig \ref{fig:enps}. Under simulated hardware conditions, with a single pass over the enrolment set, FCO slightly outperforms BPTT fine-tuning in the one-shot case on both the new and the previously seen speakers, and falls behind as K increases; both methods show a similar degree of forgetting. With ten replays, FCO outperforms BPTT fine-tuning in the one- and two-shot cases on both new and seen speakers, after which BPTT fine-tuning leads as K increases further. At one and two shots, BPTT fine-tuning forgets the seen speakers severely, with a large spread across realizations, while FCO keeps a tight spread and stable accuracy up to ten shots before forgetting gradually with larger K.

\par In summary, the pretrained network adapted by FCO demonstrated the ability to learn previously unseen samples after deployment, using updates that are local in time and space. Under simulated hardware constraints, it outperformed BPTT fine-tuning in the one-shot case with no replays, and in the one- and two-shot cases with ten replays. As $K$ increases, however, BPTT fine-tuning with the LI readout achieves higher accuracy overall. As in the QAT experiments, BPTT with the Adam optimizer serves as a strong idealized performance reference, as it is ill-suited for edge applications with stringent memory and energy constraints.
\FloatBarrier
\section{Conclusion}

In this work, we further evaluated the capabilities of the feedback-control optimizer (FCO) for event-based temporal classification. We propose a training pipeline that combines offline pretraining of an adaptive leaky integrate-and-fire (adLIF) network using backpropagation through time (BPTT) with surrogate gradients and subsequent adaptation of the FCO readout. We demonstrated
that this hybrid approach substantially improved classification
performance on these tasks while retaining the advantages
of FCO in terms of local and online learning, robustness
to quantization, and resilience to hardware variability, which
are desirable properties for edge applications in neuromorphic systems.  Finally, we further evaluated the ability of the
pretrained network to adapt to previously unseen data under simulated in-situ
deployment hardware constraints through few-shot learning experiments. We found
that the pretrained network readapted using FCO achieved
good classification performance on unseen data within a small
number of samples, without requiring excessive data samples, intensive memory access or a strict phase separation between training and inference, as it operates online after deployment. These results highlight the potential of combining offline gradient-based pretraining with lightweight on-chip adaptation to address practical implementation challenges in mixed-signal neuromorphic hardware for edge applications.

\clearpage
\bibliographystyle{IEEEtran}
\bibliography{ref}
\vspace{12pt}

\end{document}